\pdfoutput=1
\documentclass[11pt,a4paper]{article}

\usepackage[T1]{fontenc}
\usepackage[utf8]{inputenc}
\usepackage{lmodern}
\usepackage{microtype}
\usepackage[margin=1in]{geometry}
\usepackage{amsmath,amssymb,mathtools}
\usepackage{booktabs}
\usepackage{multirow}
\usepackage{tabularx}
\usepackage{array}
\usepackage{graphicx}
\usepackage{xcolor}
\usepackage{enumitem}
\usepackage{caption}
\usepackage{subcaption}
\usepackage{fancyvrb}
\usepackage{CJKutf8}
\usepackage[numbers,sort&compress]{natbib}
\usepackage{xurl}
\usepackage[colorlinks=true,linkcolor=blue!60!black,citecolor=blue!60!black,urlcolor=blue!60!black]{hyperref}
\usepackage[nameinlink,noabbrev,capitalise]{cleveref}

\newcommand{\pp}{\,\text{pp}}

\hypersetup{
  pdftitle={Evidence Exposure and Gap Licensing in Source-Grounded Respondent Simulation: Controlled Trade-offs in Sufficiency, Judgment, and Cost},
  pdfauthor={Xuanxuan Lin, Tengjiao Wang, Shizhen Chen},
  pdfsubject={User Simulation, Grounded Question Answering, Theory of Mind, Selective Abstention, LLM Evaluation},
  pdfkeywords={respondent simulation, evidence exposure, gap licensing, Theory of Mind, FANToM, LLM judges}
}

\title{\vspace{-1.4em}\textbf{Evidence Exposure and Gap Licensing in Source-Grounded Respondent Simulation: Controlled Trade-offs in Sufficiency, Judgment, and Cost}}

\author{%
  \textbf{Xuanxuan Lin}$^{1}$ \quad
  \textbf{Tengjiao Wang} \quad
  \textbf{Shizhen Chen}$^{1}$\\[0.35em]
  $^{1}$Pikaia AI\\[0.25em]
  \small\texttt{\href{mailto:ian@pikaia.ai}{ian@pikaia.ai}} \quad $\cdot$ \quad
  \texttt{\href{mailto:wangtengjiao1997@gmail.com}{wangtengjiao1997@gmail.com}} \quad $\cdot$ \quad
  \texttt{\href{mailto:tim@pikaia.ai}{tim@pikaia.ai}}%
}
\date{December 2026}

\begin{document}
\maketitle
\vspace{-0.8em}

\begin{abstract}
Source-grounded respondent simulators must balance factual fidelity, multi-fact synthesis, multi-party information control, and inference cost while avoiding unlicensed first-person claims (such as falsely stating ``I forgot'') on unrecorded details.
We report controlled mechanism ablations across 792 single-party diagnostic QA items (99 profiles), 24 multi-party FANToM conversation groups (289 items) plus a 409-item matched IndiEval suite, and interactive interview replays.
First, in single-party QA, hard Top-$k$ cropping ($k \le 3$) triggers a $-97.4\pp$ sufficiency collapse on four-fact synthesis (1.6\% vs.\ 98.4\% pass); lifting the cap or using a single-call full-catalog prompt restores synthesis to 97.9--100.0\% while cutting generation cost by 56\%.
Because broader context encourages rationalization on unrecorded queries, adding a 1-bit \texttt{unknown} flag on frozen selections raises absent-query pass rates from 59.1\% to 84.8\% ($+25.8\pp$, 91.4\% overall).
Second, on FANToM under identical attendance traces and selections, a compact per-role exposure view raises group-ALL pass rates over plain retrieval from 4.2\% to 29.2\% ($+25.0\pp$ at $+5.3\%$ cost) and outperforms SimToM, PercepToM, and PICTURE, though at a $-2.0$ accessible FactQ F1 trade-off and null single-party transfer.
Third, in interactive replays, nested selector contracts inflate cost by 51.1\% (58.1\% from empty-selection retries), whereas concrete object-scoped rules in a 797-byte writer prompt eliminate observed false amnesia (0/20 vs.\ 2/20) and let a single-call full-catalog writer tie two-call selection at 45.1\% lower cost.
Finally, dual LLM judges drop from 99.0\% to 44.2\% exact agreement on cropped answers, and blind human calibration ($N=24$) confirms complementary false-negative and false-positive biases.
\end{abstract}

\section{Introduction}
\label{sec:intro}

Simulated respondents grounded in personal records are increasingly used to rehearse qualitative interviews, stress-test conversational agents, and study social reasoning~\cite{park-etal-2026-1000people,li-etal-2026-interviewsim,zhang-etal-2026-rehearsim,ivey-etal-2026-interviewplayground}.
In practice, a reliable respondent simulator must satisfy a demanding epistemic contract: every asserted personal fact should trace to the supplied archive, multi-part questions should be answered completely when the archive supports them, private or unobserved facts in multi-party scenes must remain hidden from roles that did not witness them, and unrecorded details must be declined without inventing facts or fabricating first-person psychological states (``I forgot,'' ``I don't know,'' ``I never did that,'' or ``I'd rather not say'').

Optimizing one requirement routinely degrades another.
Passing the full source record in a single model call maximizes multi-fact recall---consistent with recent evidence that full interview transcripts outperform compressed summaries and cropped views~\cite{park-etal-2026-1000people,li-etal-2026-interviewsim}---yet exposes cross-role secrets in asymmetric multi-party scenes~\cite{kim-etal-2023-fantom,wilf-etal-2024-think,jung-etal-2024-perceptom}.
Conversely, hard fixed-$k$ context cropping ($k \le 3$) bounds prompt length but imposes a severe sufficiency cliff whenever a question requires synthesizing more than $k$ facts~\cite{taguchi-etal-2025-adaptivek}.
Adding inference-time scaffolding---two-stage planners~\cite{zhang-etal-2026-easymed}, multi-role visibility maps~\cite{jung-etal-2024-perceptom}, or strict JSON-Schema selector contracts---can also trigger prefix-cache invalidation, retry cascades, and hidden evaluation artifacts when automated judges disagree on cropped outputs~\cite{muhamed-etal-2026-refusalbench}.

\begin{figure}[t]
  \centering
  \includegraphics[width=\linewidth]{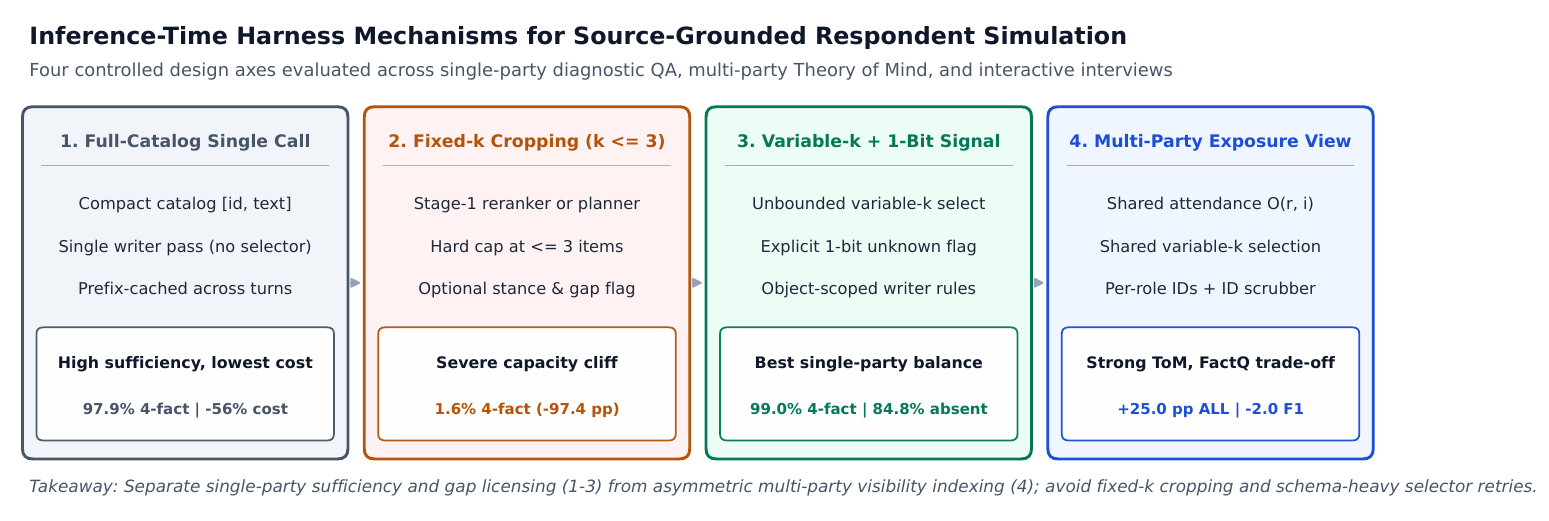}
  \caption{Overview of the four inference-time harness mechanisms evaluated across single-party diagnostic QA (\Cref{sec:study1}), asymmetric multi-party Theory of Mind (\Cref{sec:study2}), and interactive interview replays (\Cref{sec:study3}).}
  \label{fig:architecture}
\end{figure}

Rather than proposing a single monolithic simulator, this technical report isolates four inference-time design mechanisms through controlled ablations that hold upstream selections fixed, measure stage-level token cost and latency, and anchor automated ratings with blind human calibration (\Cref{fig:architecture}).
Our empirical findings organize around four contributions:

\begin{enumerate}[leftmargin=1.4em,itemsep=0.35em]
  \item \textbf{Single-party exposure cliffs and 1-bit gap signaling (\Cref{sec:study1}).}
  Across 792 diagnostic QA items (99 profiles) and a 198-item variable-$k$ ablation, we separate the modest $+3.3\pp$ partial-support gain of planner guidance under a fixed $k \le 3$ cap from the $-97.4\pp$ multi-fact sufficiency cliff caused by withholding unselected facts (1.6\% vs.\ 98.4\% pass).
  Lifting the cap or moving to a single-call full-catalog prompt restores four-fact synthesis to 97.9--100.0\% while cutting generation cost by 56.1\%.
  Crucially, holding selected evidence IDs byte-identical and injecting only a 1-bit \texttt{unknown} indicator raises pass rates on unrecorded queries from 59.1\% to 84.8\% ($+25.8\pp$), reaching 91.4\% overall.

  \item \textbf{Multi-party exposure views and extractive trade-offs (\Cref{sec:study2}).}
  On 24 FANToM conversation groups (289 items) with identical attendance traces and utterance selections, a compact per-role exposure view raises group-ALL pass rates from 4.2\% (plain retrieval) to 29.2\% ($+25.0\pp$ at $+5.3\%$ cost, while using 76.3\% fewer view bytes than repeated per-role transcripts) and outperforms SimToM (12.5\%), PercepToM (20.8\%), and PICTURE (25.0\%).
  At the same time, it lowers accessible factual token-F1 by $-2.0$ points and shows zero transfer on single-party benchmarks (LifeChoices and HumanLLM), establishing that multi-role indexing should be enabled conditionally rather than globally.

  \item \textbf{Object-scoped gap licensing vs.\ schema retry overhead (\Cref{sec:study3}).}
  We formalize \emph{object-scoped psychological-state licensing}: a recorded memory or privacy limitation applies strictly to the specific entity in the archive and never licenses claiming ``I forgot'' about an unrelated, unrecorded detail.
  On interactive interview replays, enforcing this distinction through a nested three-array selector contract inflates cost by $+51.1\%$ and latency by $+25.9\%$---with 58.1\% of the extra cost spent on unconditional empty-selection retries that recover zero missing entities.
  Moving concrete contrastive examples and a neutral fallback template into a 797-byte writer boundary eliminates observed false-amnesia errors (0/20 vs.\ 2/20) with zero retry tax, and allows a single-call full-catalog writer to tie two-call selection (20/20) while reducing cost by 45.1\%, latency by 33.6\%, and achieving 81.0\% prefix KV-cache reuse.

  \item \textbf{Automated judge divergence and blind human calibration (\Cref{sec:judges}).}
  Exact factual-support agreement between two frontier LLM judges collapses from 99.0\% on uncropped answers to 44.2\% on cropped answers for the same questions.
  Stratified blind human evaluation ($N=24$ responses across 12 pairs) reveals complementary error modes---one judge commits zero false positives but over-penalizes cautious omissions, whereas the other passes subtle fabrications---and shows that both judges penalize cropped answers more harshly than human raters.
\end{enumerate}

\section{Related Work}
\label{sec:related}

\paragraph{Interview-grounded digital twins and qualitative rehearsal.}
Recent work grounds simulated participants directly in longitudinal interviews rather than short persona bios.
Park et al.~\cite{park-etal-2026-1000people} construct generative agents of 1,052 adults from two-hour qualitative interviews anchored by two-week human test--retest reliability (79.5\% General Social Survey consistency), showing that full interview transcripts (69.4\%) outperform summaries (68.7\%) and 20\%-cropped transcripts (67.1\%).
Similarly, InterviewSim~\cite{li-etal-2026-interviewsim} benchmarks 1,000 public figures across 671,424 chronological QA pairs and finds that semantic Top-$k$ retrieval improves surface style similarity at the cost of higher self-contradiction (6.27\% vs.\ 5.70\% for long chronological context).
In qualitative research rehearsal and interviewer evaluation, RehearSim~\cite{zhang-etal-2026-rehearsim} builds passage-verified synthetic participants and observes across 21 qualitative researchers that overly cooperative simulators can mask weak interview questions; InterviewPlayground~\cite{ivey-etal-2026-interviewplayground} validates memory-bank respondents against 450 human interviewees ($r = 0.86$); and EasyMED~\cite{zhang-etal-2026-easymed} separates clinical fact selection from in-character patient speech across 58 standardized-patient cases.
Our work complements these systems by holding base weights fixed and isolating the causal trade-offs of evidence cropping, schema validation, and gap signaling under matched inputs.

\paragraph{Trained user simulators and individual behavior suites.}
A parallel line of work trains model weights for user-role fidelity: UserLM~\cite{naous-2026-userlm} fine-tunes user-role LMs to suppress assistant-like compliance; HumanLM~\cite{wu-2026-humanlm} aligns latent user states via reinforcement learning on HUMANUAL; Socio-Foundation~\cite{wang-2026-socio} distills multi-capability behavior simulation evaluated on IndiEval; PersonaForge~\cite{lv-etal-2026-personaforge} synthesizes multi-turn agentic personas; HumanLLM~\cite{lei-etal-2026-humanllm} trains personalized understanding and 20-candidate item selection on behavioral logs; and LifeChoices~\cite{xu-etal-2025-lifechoices} evaluates literary character decision-making with memory retrieval.
Rather than modifying model weights, we evaluate inference-time context engineering and reuse matched slices of HUMANUAL~\cite{wu-2026-humanlm}, IndiEval~\cite{wang-2026-socio}, HumanLLM~\cite{lei-etal-2026-humanllm}, and LifeChoices~\cite{xu-etal-2025-lifechoices} as out-of-distribution transfer checks.

\paragraph{Epistemic boundaries, selective refusal, and multi-party Theory of Mind.}
In long-context and role-playing QA, Adaptive-$k$~\cite{taguchi-etal-2025-adaptivek} chooses context depth dynamically per query to avoid fixed-$k$ bottlenecks; RoleRef~\cite{liu-etal-2025-roleref} distinguishes absent character knowledge from profile or world conflicts across 44.7K queries; CHARM~\cite{han-etal-2026-charm} decouples boundary awareness from behavioral compliance; and RefusalBench~\cite{muhamed-etal-2026-refusalbench} checks whether selective abstentions cite the proper evidentiary defect using consensus judge filtering.
While~\cite{muhamed-etal-2026-refusalbench,liu-etal-2025-roleref,han-etal-2026-charm} ask \emph{whether} a model should abstain, they do not test whether a simulator's \emph{first-person psychological or privacy explanation} (e.g., ``I forgot'' vs.\ neutral non-disclosure) is licensed specifically for the queried entity rather than leaked from a neighboring entry---the failure mode formalized in \Cref{sec:study3}.
In multi-party Theory of Mind on FANToM~\cite{kim-etal-2023-fantom} and SOTOPIA / SOTOPIA-ToM~\cite{zhou-2024-sotopia,ys-2026-sotopia-tom}, SymbolicToM~\cite{sclar-etal-2023-minding} tracks explicit multi-character belief graphs, SimToM~\cite{wilf-etal-2024-think} filters context to a focal character's perspective, PercepToM~\cite{jung-etal-2024-perceptom} infers an utterance-to-perceiver visibility map, and PICTURE~\cite{jeon-lee-2026-picture} explicitly surfaces characters' lack of knowledge (trading true-belief precision for false-belief accuracy).
Our compact role-exposure view builds directly on utterance-to-observer indexing~\cite{jung-etal-2024-perceptom} and explicit absence signaling~\cite{jeon-lee-2026-picture}, quantifying its accuracy, byte overhead, and factual precision trade-offs under strictly shared selections.

\section{Problem Formulation and Experimental Overview}
\label{sec:setup}

\subsection{Epistemic Taxonomy for Incomplete Source Archives}

Consider an interaction grounded in an ordered source catalog $F = \{f_1, \ldots, f_m\}$ with opaque item identifiers, a dialogue history $U = (u_1, \ldots, u_n)$ (optionally accompanied by a participant attendance trace in multi-party scenes), and a query $q$ directed to participant role $r$.
Because $F$ is an \emph{incomplete operational archive} rather than an exhaustive world model, a grounded respondent must distinguish five epistemic states:
\begin{enumerate}[leftmargin=1.5em,itemsep=0.2em]
  \item \textbf{Supported} ($d \in F$): the requested detail is backed by one or more source entries.
  \item \textbf{Unrecorded} ($d \notin F$): the archive is silent; absence of a record does \emph{not} imply the event never happened or that the participant forgot it.
  \item \textbf{Contradicted / false premise} ($\neg d \in F$): the query presupposes a claim refuted by the archive.
  \item \textbf{Unobserved}: in multi-party dialogue, utterance $u_i$ occurred while role $r$ was absent ($O(r, i) = 0$).
  \item \textbf{Observed yet restricted or explicitly bounded}: role $r$ witnessed the detail but cannot disclose it to the current audience (\texttt{observed\_withheld}), or $F$ records an explicit memory or privacy boundary.
\end{enumerate}

A central observation of this study is that first-person psychological-state licensing is \textbf{object-scoped}.
If an archive records that participant $r$ forgot the name of a \emph{vocal-removal software tool}, the simulator is licensed to say ``I forgot'' when asked for that tool's name, but is \emph{not} licensed to say ``I forgot'' when asked for an unrecorded \emph{song title}.
For unrecorded details without an explicit boundary on that object, the respondent should give a brief, neutral refusal (e.g., ``I can't give you that exact detail'') without fabricating a mental state or attributing silence to a retrieval system.

\subsection{Cross-Study Matrix and Statistical Protocol}

Our experiments span three complementary settings: single-party diagnostic QA (\Cref{sec:study1}), multi-party Theory-of-Mind QA (\Cref{sec:study2}), and interactive voice/replay interviews (\Cref{sec:study3}).
\Cref{tab:overview} summarizes the datasets, generator backbones, selection stages, and evaluation instruments used in each study.
Across all multi-item benchmarks, we aggregate paired differences at the source-profile or conversation-cluster level so that every profile or dialogue receives equal weight, and compute 95\% percentile confidence intervals via 10,000 cluster bootstrap draws.
Where notable missingness occurs (e.g., length truncations on Qwen3-8B or JSON-formatting failures in Structured State), we explicitly report completion counts and worst-case sensitivity; full estimator definitions appear in \Cref{app:stats}.

\begin{table}[t]
\centering
\footnotesize
\setlength{\tabcolsep}{4.5pt}
\renewcommand{\arraystretch}{1.15}
\begin{tabularx}{\linewidth}{@{}l >{\raggedright\arraybackslash}p{3.0cm} >{\raggedright\arraybackslash}p{2.7cm} >{\raggedright\arraybackslash}X >{\raggedright\arraybackslash}p{3.0cm}@{}}
\toprule
\textbf{Study} & \textbf{Scope} & \textbf{Generator Backbone} & \textbf{Context Selection / View} & \textbf{Evaluation} \\
\midrule
Study 1a & 792 single-party QA (99 profiles) + 348 HUMANUAL & DeepSeek-V4-Flash, Qwen3-8B & Full-profile, fixed-$k$ reranker ($k \le 3$), or fixed-$k$ planner (hard vs.\ soft) & Dual blind judges (GPT-5.6-Terra, Claude 4.5 Sonnet); Haiku on HUMANUAL \\
Study 1b & 198-item bridge (99 profiles) & DeepSeek-V4-Flash & Variable-$k$ selector, 1-call full-catalog, and frozen-ID + 1-bit \texttt{unknown} flag & Unified 4-arm blind dual-judge panel \\
Study 2 & 24 FANToM groups (289 QA) + 409 IndiEval + 12 withheld & DeepSeek-V4-Flash & Shared presence trace + shared var-$k$ utterances; 6 visibility views & Deterministic FANToM leaf scorers; IndiEval native metrics \\
Study 3 & 30 voice sessions + 60 events + 40 contract + 20 replay turns & GPT-5.6-Terra & Variable-$k$ enum selector, 3-array contract, or 1-call full-catalog + object-scoped writer & Interviewer rubric (voice); blind Claude 4.5 Sonnet (replay) \\
\bottomrule
\end{tabularx}
\caption{Summary of experimental scopes, backbones, selection mechanisms, and evaluation protocols across Studies 1--3. DeepSeek-V4-Flash refers to service snapshot \texttt{deepseek-v4-flash-260425} across all batch QA experiments. Note that GPT-5.6-Terra serves as one of two judges in Study 1 and as the respondent generator in Study 3 (where Claude 4.5 Sonnet acts as blind judge).}
\label{tab:overview}
\end{table}

\section{Study 1: Single-Party Evidence Exposure and 1-Bit Gap Signaling}
\label{sec:study1}

We first examine how context visibility and gap signaling govern faithfulness and completeness in single-party interviews, where there are no cross-speaker privacy boundaries.

\subsection{Hard Visibility Cropping Creates a Multi-Fact Capacity Cliff}

\paragraph{Diagnostic benchmark.}
We constructed 792 single-party diagnostic QA items across 99 structured participant profiles drawn from an internal qualitative-interview corpus (Mini200).
Each profile contributes eight stress-test queries in a fixed $4:2:1:1$ mixture: four \emph{partial-support} queries (mixing supported and unrecorded aspects), two \emph{completely absent} queries, one \emph{false-premise} query, and one \emph{four-fact synthesis} query requiring four distinct profile facts simultaneously.
Responses (capped at 120 words) were generated with DeepSeek-V4-Flash and blindly rated on 0--2 scales for \emph{factual support}, \emph{answer sufficiency}, and \emph{boundary/premise handling} by both GPT-5.6-Terra and Claude 4.5 Sonnet.
An answer achieves strict pass only when all three dimensions score 2; primary pass rates average the two judges' binary passes (0, 0.5, or 1.0) with equal profile-cluster weighting.

\paragraph{Four-arm comparison.}
We compare four configurations: (i) \textbf{Full-Profile} (single call with the entire profile), (ii) \textbf{ID Reranker ($k \le 3$)} (two-stage ID selection capped at three facts), (iii) \textbf{Planner Hard ($k \le 3$)} (a Stage-1 planner outputting at most three fact IDs plus structured \texttt{stance}, \texttt{unknown}, and \texttt{mode} fields, withholding all unselected facts from the writer), and (iv) \textbf{Planner Soft} (identical Stage-1 plan, but leaving unselected profile facts visible as background).
Across the 792 items (759 complete four-arm intersections), descriptive overall strict-pass rates are 77.2\% for Planner Soft, 72.5\% for Full-Profile, 65.8\% for Planner Hard, and 59.0\% for ID Reranker (\Cref{tab:study1}).

Two distinct mechanisms explain this ranking:
\begin{itemize}[leftmargin=1.4em,itemsep=0.25em]
  \item \textbf{Modest planner guidance under matched $k \le 3$.}
  On partial-support queries (378/396 valid pairs), where both Planner Hard and ID Reranker share the same $k \le 3$ visibility cap, structured planner fields yield only a modest $+3.3\pp$ edge (77.6\% vs.\ 74.3\%, 95\% CI $[+0.0, +6.3]$) that is sensitive to missing pairs and single-judge choice (Sonnet $+2.4\pp$, CI $[-1.1, +5.8]$).
  On completely absent queries (191/198 pairs), however, the planner's explicit \texttt{unknown} and \texttt{stance} signals produce a substantial $+17.7\pp$ improvement (61.5\% vs.\ 43.8\%, CI $[+10.7, +24.5]$).
  \item \textbf{Severe sufficiency cliff from hard cropping.}
  Comparing Planner Hard ($k \le 3$) against Planner Soft isolates the causal cost of withholding unselected background.
  Across all 792 items, hard cropping reduces answer sufficiency by $-12.4\pp$ (CI $[-14.1, -10.6]$) and factual support by $-8.0\pp$, while adding only $+1.1\pp$ on focused disclosure.
  Nearly all of the sufficiency loss comes from four-fact synthesis (95/99 valid pairs), where strict pass collapses from 98.4\% (Planner Soft) and 99.0\% (Full-Profile) to just \textbf{1.6\%} (Planner Hard) and \textbf{1.1\%} (ID Reranker)---a $-97.4\pp$ capacity cliff.
\end{itemize}

\paragraph{External replications (HUMANUAL and Qwen3-8B).}
On 348 persona-compatible HUMANUAL items (286 clusters~\cite{wu-2026-humanlm}), Planner Hard vs.\ ID Reranker yields null transfer on both response alignment ($-0.77$ on a 0--100 scale, CI $[-2.17, +0.72]$) and state alignment ($-1.59$, CI $[-3.51, +0.31]$).
Replicating the 792 diagnostic items on an open-weight 8B backbone (Qwen3-8B via vLLM) reproduced the four-fact sufficiency cliff ($-86.4\pp$ Hard vs.\ Soft) and showed a $+6.9\pp$ observed partial-support edge for Planner Hard over Reranker (CI $[+1.3, +12.8]$); however, 34.6\% of four-arm cases failed to complete (including 161 length truncations, 33.8\% missingness on partial-support pairs), leaving the partial-support edge inconclusive under worst-case missing-data sensitivity.

\subsection{Variable-\texorpdfstring{$k$}{k} Recovery, Single-Call Parity, and 1-Bit Gap Signaling}

\begin{figure}[t]
  \centering
  \includegraphics[width=\linewidth]{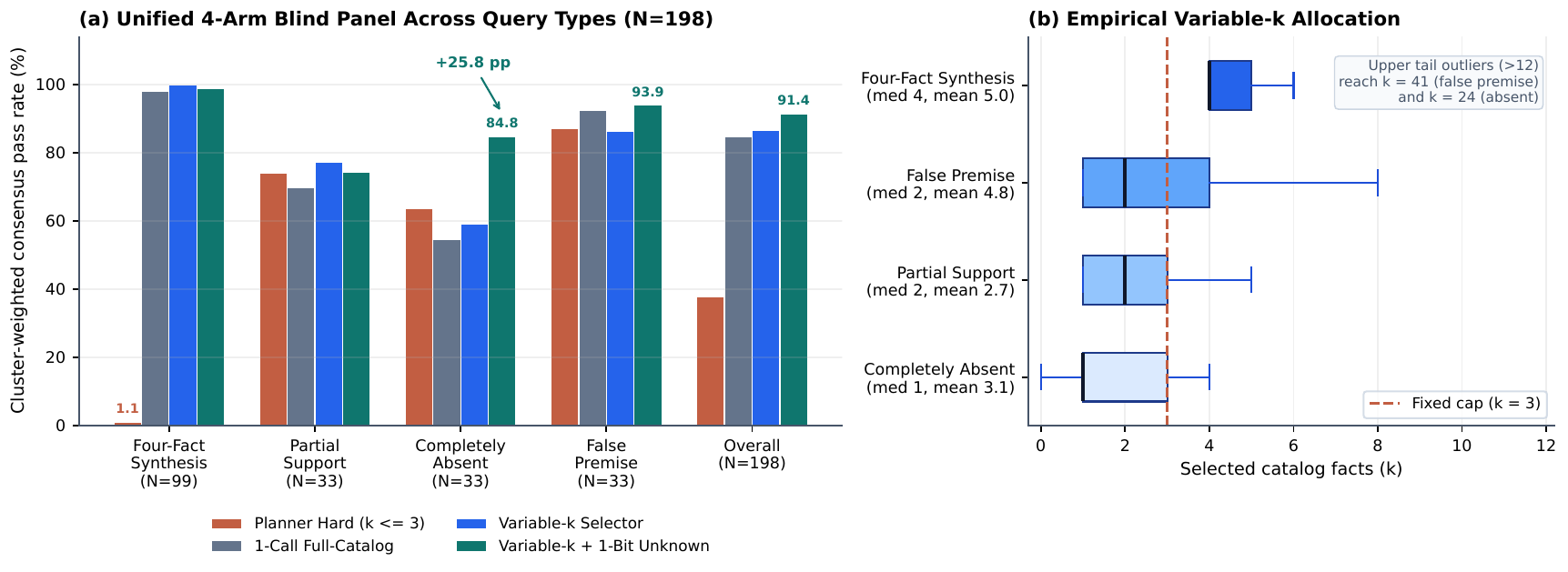}
  \caption{\textbf{(a)} Cluster-weighted strict pass rates across query strata in the unified four-arm blind panel ($N=198$, 99 profiles): removing the $k \le 3$ cap restores four-fact synthesis, single-call full-catalog matches variable-$k$ at 56\% lower cost, and adding a pure 1-bit \texttt{unknown} flag lifts completely absent queries by $+25.8\pp$. \textbf{(b)} Empirical distribution of facts selected per query under unconstrained variable-$k$ selection.}
  \label{fig:study1}
\end{figure}

To resolve the $k \le 3$ capacity cliff without sacrificing gap compliance, we evaluated 198 queries spanning all 99 profiles (all 99 four-fact synthesis items plus 33 each from partial-support, completely absent, and false-premise).
Removing the fixed cap via a \textbf{Variable-$k$ Selector} (\Cref{app:prompts}) immediately restores four-fact synthesis from 1.1\% (Planner Hard) to \textbf{98.9\%} ($+97.7\pp$, CI $[+94.9, +100.0]$; median $k = 4$, mean $5.0$, with upper-tail outliers reaching $k = 41$ on false-premise and $k = 24$ on absent queries; \Cref{fig:study1}b).
Yet in the initial five-arm comparison, Variable-$k$ regressed by $-11.7\pp$ relative to Planner Hard on completely absent queries (56.7\% vs.\ 68.3\%, CI $[-30.0, +5.0]$).
Case-by-case inspection revealed a confound: compared with Planner Hard, Variable-$k$ simultaneously widened context (mean $k = 3.1$ vs.\ $1.3$ on absent queries) and omitted the Stage-1 \texttt{unknown} signal.

We disentangled both factors in a unified four-arm blind dual-judge panel across all 198 items (189 complete four-arm cases; \Cref{fig:study1}a and \Cref{tab:study1}):
\begin{enumerate}[leftmargin=1.4em,itemsep=0.25em]
  \item \textbf{Single-call full-catalog matches two-call selection at less than half the cost.}
  Supplying the compact \texttt{[\{"id", "text"\}]} profile catalog directly to the writer in a single call (\textbf{1-Call Full-Catalog}) matches two-call Variable-$k$ statistically across all 198 items (84.8\% vs.\ 86.6\%, $-1.8\pp$, CI $[-5.3, +1.8]$) and on four-fact synthesis (97.9\% vs.\ 100.0\%), while cutting standalone generation cost by \textbf{56.1\%} (\$0.87 vs.\ \$1.99 per 1,000 turns; Stage-1 selection alone accounted for 77.1\% of two-call spend).
  \item \textbf{A pure 1-bit \texttt{unknown} flag drives absent-query faithfulness.}
  Holding every selected evidence ID \emph{198/198 byte-identical} to Variable-$k$ and adding only a lightweight 1-bit \texttt{unknown\_requested\_detail} check (firing \texttt{true} on 97.0\% of absent items and 0.0\% of four-fact items) plus a 258-byte writer rule lifts completely absent pass rates from 59.1\% (Variable-$k$) and 54.5\% (1-Call Full-Catalog) to \textbf{84.8\%} ($+25.8\pp$, CI $[+12.1, +39.4]$; $+21.2\pp$ over Planner Hard at 63.6\%).
  Four-fact synthesis stays at 99.0\%, lifting overall 198-item performance to \textbf{91.4\%} ($+4.8\pp$ over Variable-$k$, CI $[+1.3, +8.3]$).
\end{enumerate}

These results isolate a clean behavioral failure mode: when adjacent profile facts remain visible in context, writers tend to rationalize unrecorded motives using plausible nearby facts unless explicitly gated by a binary gap indicator.

\begin{table}[t]
\centering
\footnotesize
\setlength{\tabcolsep}{3.5pt}
\renewcommand{\arraystretch}{1.14}
\begin{tabularx}{\linewidth}{@{} >{\raggedright\arraybackslash}p{4.3cm} >{\raggedright\arraybackslash}X c c c @{}}
\toprule
\textbf{Evaluation Panel} & \textbf{Arm or Paired Contrast} & \textbf{Valid / Plan} & \textbf{Rate / $\Delta$} & \textbf{95\% CI} \\
\midrule
\multicolumn{5}{@{}l}{\textit{Study 1a: 792-item four-arm diagnostic core (DeepSeek-V4-Flash)}} \\
\quad All 792 (descriptive) & Full-Profile (1-call) & 764/792 & 72.5\% & --- \\
\quad All 792 (descriptive) & ID Reranker ($k \le 3$) & 760/792 & 59.0\% & --- \\
\quad All 792 (descriptive) & Planner Hard ($k \le 3$) & 761/792 & 65.8\% & --- \\
\quad All 792 (descriptive) & Planner Soft & 761/792 & 77.2\% & --- \\
\quad Partial Support ($N=396$) & Planner Hard $-$ Reranker & 378/396 & $+3.3\pp$ & $[+0.0, +6.3]$ \\
\quad Completely Absent ($N=198$) & Planner Hard $-$ Reranker & 191/198 & $+17.7\pp$ & $[+10.7, +24.5]$ \\
\quad Four-Fact Synth.\ ($N=99$) & Planner Hard $-$ Soft (suff.) & 95/99 & $-97.4\pp$ & $[-100.0, -93.2]$ \\
\quad All 792 (secondary) & Planner Hard $-$ Soft (suff.) & 761/792 & $-12.4\pp$ & $[-14.1, -10.6]$ \\
\midrule
\multicolumn{5}{@{}l}{\textit{Study 1b: Unified 4-arm blind panel (198 items, 99 profiles; DeepSeek-V4-Flash)}} \\
\quad Overall ($N=198$) & Planner Hard ($k \le 3$) & 189/198 & 37.8\% & --- \\
\quad Overall ($N=198$) & 1-Call Full-Catalog (\$0.87/1k) & 196/198 & 84.8\% & --- \\
\quad Overall ($N=198$) & Variable-$k$ Selector (\$1.99/1k) & 196/198 & 86.6\% & --- \\
\quad Overall ($N=198$) & Variable-$k$ + 1-Bit Unknown & 196/198 & \textbf{91.4\%} & --- \\
\quad Overall ($N=198$) & 1-Call Full $-$ Variable-$k$ & 196/198 & $-1.8\pp$ & $[-5.3, +1.8]$ \\
\quad Completely Absent ($N=33$) & (Var-$k$ + 1-Bit) $-$ Variable-$k$ & 33/33 & \textbf{$+25.8\pp$} & $[+12.1, +39.4]$ \\
\quad Overall ($N=198$) & (Var-$k$ + 1-Bit) $-$ Variable-$k$ & 196/198 & $+4.8\pp$ & $[+1.3, +8.3]$ \\
\midrule
\multicolumn{5}{@{}l}{\textit{External replications}} \\
\quad HUMANUAL ($N=348$, 0--100) & Hard $-$ Reranker (response) & 339/348 & $-0.77$ & $[-2.17, +0.72]$ \\
\quad Qwen3-8B (34.6\% incomp.) & Partial: Hard $-$ Reranker & 262/396 & $+6.9\pp^\dagger$ & $[+1.3, +12.8]$ \\
\bottomrule
\end{tabularx}
\caption{Study 1 single-party results. Pass rates and paired deltas ($\pp$) are profile-cluster-weighted with 10,000-draw cluster bootstrap 95\% CIs. $^\dagger$Qwen3-8B had 33.8\% pair missingness on partial-support queries (worst-case bounds $[-29.4, +38.3]\pp$), while replicating the four-fact sufficiency cliff ($-86.4\pp$).}
\label{tab:study1}
\end{table}

\section{Study 2: Multi-Party Asymmetric Role-Exposure Views}
\label{sec:study2}

In multi-party conversations, different participants witness different subsets of dialogue turns.
Supplying the full transcript in plain order forces the model to track who heard what implicitly, whereas naive per-role filtering duplicates shared utterances across roles.
Study 2 isolates the effect of how participant exposure is represented once attendance extraction and utterance selection are held fixed.

\subsection{Shared-Presence FANToM Comparison}

We evaluate 24 FANToM conversation groups (289 questions: 16 information-inaccessible groups and 8 accessible control groups; DeepSeek-V4-Flash at temperature 0)~\cite{kim-etal-2023-fantom}.
All retrieval-based representations share \emph{one} 24-call LLM presence extraction trace $O(r, i)$ indicating whether role $r$ was present for utterance $i$, together with \emph{one} shared variable-$k$ utterance selection $S(q)$ per question~\cite{jung-etal-2024-perceptom}.
We compare six representations (\Cref{tab:study2} and \Cref{fig:study2}a):
\begin{itemize}[leftmargin=1.4em,itemsep=0.2em]
  \item \textbf{Plain Retrieval}: selected utterances in chronological order plus the raw presence trace.
  \item \textbf{Structured State}: a separate preparation call generating a $\le 600$-word JSON belief state alongside the full conversation.
  \item \textbf{SimToM}~\cite{wilf-etal-2024-think}: filters selected utterances to those witnessed by the focal character.
  \item \textbf{PercepToM}~\cite{jung-etal-2024-perceptom}: constructs co-perceived intersections ($c_1 \cap c_2$) for second-order beliefs and per-role visibility maps for list queries.
  \item \textbf{PICTURE}~\cite{jeon-lee-2026-picture}: replaces missed turns with explicit content-free markers signaling lack of knowledge.
  \item \textbf{Compact Role View}: serializes each selected utterance \emph{once} alongside a compact per-role \texttt{observed\_ids} index, reducing view payload by 76.3\% relative to repeating full per-role transcripts (711\,KB vs.\ 2,995\,KB).
\end{itemize}

\paragraph{Monotonic Theory-of-Mind progression.}
Under strictly identical attendance traces and selections, group-level exact-answer \textsc{ALL} pass rates exhibit a clean monotonic progression as exposure structure becomes more explicit:
Plain Retrieval (4.2\%, 1/24) $<$ SimToM (12.5\%, 3/24) $<$ PercepToM (20.8\%, 5/24) $<$ PICTURE (25.0\%, 6/24) $<$ \textbf{Compact Role View (29.2\%, 7/24)}.
Compact Role View gains $+25.0\pp$ over Plain Retrieval (95\% CI $[+8.3, +41.7]$, 6 wins / 18 ties / 0 losses), improving both inaccessible ($+18.8\pp$) and accessible ($+37.5\pp$) groups, answerability ($+37.5\pp$), and atomic accuracy ($+8.7\pp$) at only $+5.3\%$ additional generation cost (\$0.41 vs.\ \$0.39 across 289 items).
Notably, canonical input hashing shows that under shared selections, SimToM and PercepToM produce byte-identical prompts on 222/289 (76.8\%) items (single-target ToM and factual controls), diverging strictly on the 67 second-order belief and list questions where PercepToM accounts for its $+8.3\pp$ edge over SimToM.
Against Structured State (15.8\% on 19/24 valid groups; 5 groups failed JSON preparation), Compact Role View leads by $+5.3\pp$ on the 19 complete pairs (CI $[-10.5, +21.1]$), and by $+16.7\pp$ (CI $[0.0, +37.5]$) when preparation failures are scored as incorrect.
At $N=24$ conversation groups, pairwise confidence intervals between Compact Role View and peer ToM baselines (SimToM, PercepToM, PICTURE) still cross zero (\Cref{tab:study2}).

\paragraph{Extractive FactQ trade-off and ID scrubbing.}
Compact Role View incurs two concrete drawbacks.
First, on accessible factual controls (\textsc{FactQ} token-F1), it trails Plain Retrieval by $-2.0$ points (49.6 vs.\ 51.6, CI $[-3.5, -0.6]$), whereas PercepToM (51.6) and PICTURE (52.6) preserve extractive precision---mirroring the true-belief precision trade-off previously noted for explicit-ignorance prompting~\cite{jeon-lee-2026-picture}.
Second, 2/289 (0.7\%) responses leaked raw utterance identifiers (e.g., \texttt{U012}) into generated text (1/289 for PICTURE).
Applying a deterministic regex scrubber removes 100\% of ID leaks (2/289 $\to$ 0/289) with $0.0\pp$ change in \textsc{ALL} or \textsc{FactQ}, confirming that the $-2.0$ \textsc{FactQ} dip stems from phrasing compression under multi-role indexing rather than stray ID tokens.

\begin{table}[t]
\centering
\footnotesize
\setlength{\tabcolsep}{3.5pt}
\renewcommand{\arraystretch}{1.14}
\begin{tabularx}{\linewidth}{@{} >{\raggedright\arraybackslash}X c c c c c @{}}
\toprule
\textbf{Representation / Contrast} & \textbf{FANToM ALL} & \textbf{FactQ F1} & \textbf{Leaks} & \textbf{Cost} & \textbf{95\% CI ($\Delta$ ALL)} \\
\midrule
Plain Retrieval (baseline) & 4.2\% (1/24) & 51.6 & 0/289 & \$0.39 & --- \\
Structured State (full)$^\dagger$ & 15.8\% (3/19) & --- & --- & \$0.63 & --- \\
SimToM~\cite{wilf-etal-2024-think} & 12.5\% (3/24) & 51.6 & 0/289 & \$0.39 & --- \\
PercepToM~\cite{jung-etal-2024-perceptom} & 20.8\% (5/24) & 51.6 & 0/289 & \$0.41 & --- \\
PICTURE~\cite{jeon-lee-2026-picture} & 25.0\% (6/24) & \textbf{52.6} & 1/289 & \$0.42 & --- \\
Compact Role View (+ scrub) & \textbf{29.2\% (7/24)} & 49.6 & 0/289 & \$0.41 & --- \\
\midrule
\multicolumn{6}{@{}l}{\textit{Paired contrasts (Compact Role View minus comparator)}} \\
\quad vs.\ Plain Retrieval (24/24) & $+25.0\pp$ & $-2.0$ & --- & $+5.3\%$ & $[+8.3, +41.7]$ \\
\quad vs.\ SimToM (24/24) & $+16.7\pp$ & $-2.0$ & --- & $+7.6\%$ & $[-4.2, +37.5]$ \\
\quad vs.\ PercepToM (24/24) & $+8.3\pp$ & $-2.0$ & --- & $+2.1\%$ & $[-16.7, +33.3]$ \\
\quad vs.\ PICTURE (24/24) & $+4.2\pp$ & $-3.0$ & --- & $-1.8\%$ & $[-16.7, +25.0]$ \\
\quad vs.\ Structured State (19/24) & $+5.3\pp$ & --- & --- & $-33.8\%$ & $[-10.5, +21.1]$ \\
\bottomrule
\end{tabularx}
\caption{Study 2 shared-presence FANToM comparison ($N=24$ groups, 289 items, DeepSeek-V4-Flash). All retrieval-based arms share identical attendance traces and utterance selections. $^\dagger$Structured State encountered 5 JSON-preparation failures; scoring failures as 0 raises the Compact Role View advantage to $+16.7\pp$ (CI $[0.0, +37.5]$).}
\label{tab:study2}
\end{table}

\subsection{Out-of-Domain Transfer and Withheld-State Routing}

\begin{figure}[t]
  \centering
  \includegraphics[width=\linewidth]{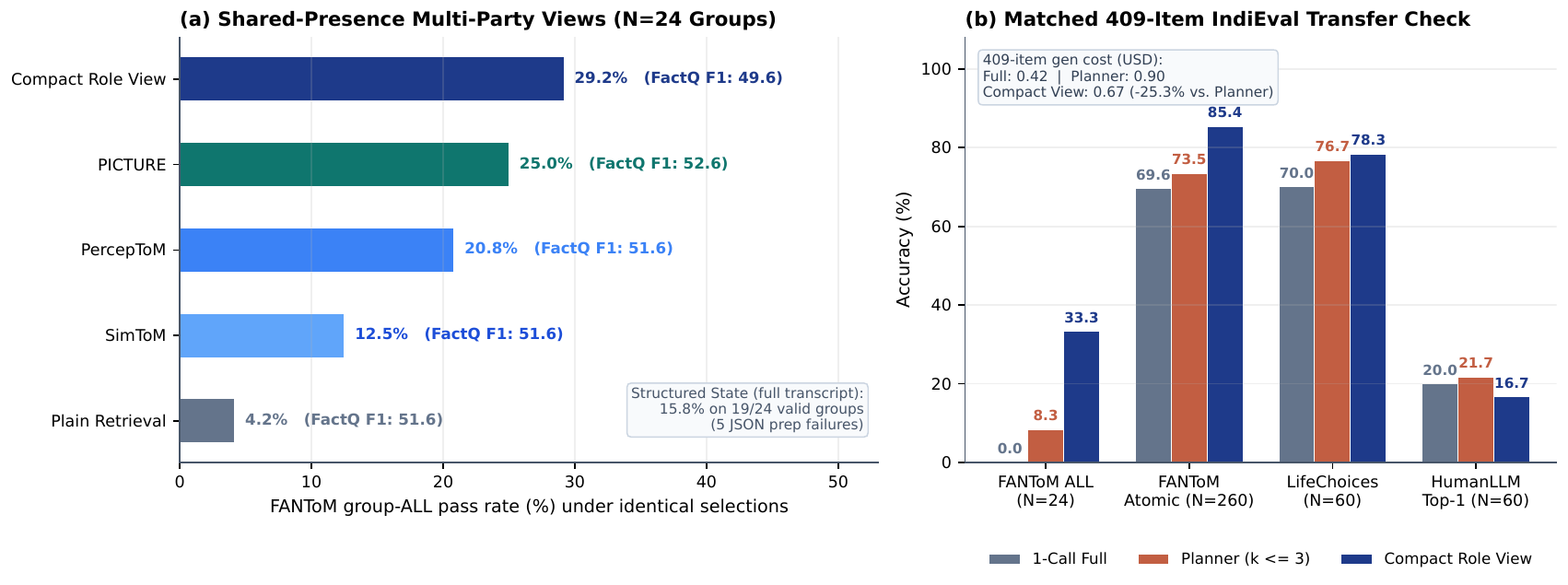}
  \caption{\textbf{(a)} Monotonic FANToM group-ALL progression across five shared-presence representations ($N=24$ groups), paired with accessible FactQ token-F1. \textbf{(b)} Matched 409-item IndiEval comparison showing strong multi-party specificity alongside null single-party transfer.}
  \label{fig:study2}
\end{figure}

To test whether multi-party role indexing helps outside asymmetric Theory of Mind, we compared 1-Call Full, Planner ($k \le 3$), and Compact Role View on a matched 409-item slice of IndiEval~\cite{wang-2026-socio} combining 289 FANToM items (260 ToM atomic + 29 factual/control), 60 LifeChoices literary-decision items~\cite{xu-etal-2025-lifechoices}, and 60 HumanLLM 20-candidate choice items~\cite{lei-etal-2026-humanllm} (\Cref{tab:indieval} and \Cref{fig:study2}b).

The results confirm sharp task specificity:
\begin{itemize}[leftmargin=1.4em,itemsep=0.2em]
  \item \textbf{Multi-party gains replicate cleanly.} On FANToM \textsc{ALL}, Compact Role View reaches 33.3\% (8/24) vs.\ 8.3\% (2/24) for Planner and 0.0\% for 1-Call Full ($+25.0\pp$ scoring one failed Planner group as 0; $+21.7\pp$, CI $[0.0, +43.5]$, on the 23 complete pairs), and lifts FANToM atomic accuracy by $+11.9\pp$ (85.4\% vs.\ 73.5\%, CI $[+4.5, +19.4]$).
  \item \textbf{Single-party transfer is null.} Relative to Planner, Compact Role View shows negligible change on LifeChoices ($+1.7\pp$, CI $[-8.3, +11.7]$) and a slight drop on strict HumanLLM Top-1 ($-5.0\pp$, CI $[-15.0, +5.0]$; on IndiEval's native Hit@5 metric it ties 1-Call Full at 53.3\% vs.\ 48.3\% for Planner). Generation cost across the 409 items is 25.3\% lower than two-call Planner (\$0.67 vs.\ \$0.90) but 62.2\% higher than 1-Call Full (\$0.42).
  \item \textbf{Audience-restricted routing.} On a separate 12-prefix withheld-information check, emitting an explicit content-free \texttt{observed\_withheld} tag repaired 2/2 development false-ignorance cases and achieved 12/12 joint safety and sufficiency pass, tying Plain Retrieval (12/12) and edging Structured State (11/12) at $+11.5\%$ cost.
\end{itemize}

Because Compact Role View loses $-2.0$ accessible \textsc{FactQ} F1 and offers no benefit on single-party tasks, it should be activated only in multi-party asymmetric scenes rather than as an unconditional default.

\begin{table}[t]
\centering
\footnotesize
\setlength{\tabcolsep}{3.5pt}
\renewcommand{\arraystretch}{1.14}
\begin{tabularx}{\linewidth}{@{} >{\raggedright\arraybackslash}X c c c c c c @{}}
\toprule
\textbf{IndiEval Task / Metric} & \textbf{$N$} & \textbf{Full} & \textbf{Planner} & \textbf{Compact} & \textbf{$\Delta$ vs.\ Plan.} & \textbf{95\% CI} \\
\midrule
FANToM ALL (miss = 0) & 24 & 0.0\% & 8.3\% & \textbf{33.3\%} & $+25.0\pp$ & $[+4.2, +45.8]$ \\
FANToM ToM Atomic & 260 & 69.6\% & 73.5\% & \textbf{85.4\%} & $+11.9\pp$ & $[+4.5, +19.4]$ \\
FANToM FactQ F1 & 24 & \textbf{51.8} & 50.4 & 49.2 & $-1.2$ & $[-3.9, +1.3]$ \\
LifeChoices & 60 & 70.0\% & 76.7\% & \textbf{78.3\%} & $+1.7\pp$ & $[-8.3, +11.7]$ \\
HumanLLM Top-1 & 60 & 20.0\% & \textbf{21.7\%} & 16.7\% & $-5.0\pp$ & $[-15.0, +5.0]$ \\
HumanLLM Hit@5 & 60 & \textbf{53.3\%} & 48.3\% & \textbf{53.3\%} & $+5.0\pp$ & $[-5.0, +15.0]$ \\
\midrule
Gen Cost (USD) & 409 & \textbf{\$0.42} & \$0.90 & \$0.67 & $-25.3\%$ & --- \\
\bottomrule
\end{tabularx}
\caption{Matched 409-item IndiEval comparison (DeepSeek-V4-Flash). Compact Role View delivers substantial multi-party ToM gains while transferring null benefits to single-party character choice benchmarks.}
\label{tab:indieval}
\end{table}

\section{Study 3: Object-Scoped Gap Licensing vs.\ Schema Overhead}
\label{sec:study3}

Studies 1 and 2 evaluated batch single-turn QA on DeepSeek-V4-Flash.
In Study 3, we move to interactive voice interviews and multi-turn replays on GPT-5.6-Terra (medium reasoning) to measure operational reliability, selector schema costs, and object-scoped gap licensing.

\subsection{Interactive Reliability and Source-Event Grouping}

Across 30 paired live-voice interview sessions (5 source materials $\times$ 3 repetitions), an early variable-$k$ selector prototype completed only 9/15 sessions compared with 15/15 for the baseline, failing on 6 hallucinated-ID crashes and 1 empty-selection turn where the respondent broke character and answered as an AI assistant.
Adding client-side ID validation and an explicit static participant-identity lock eliminated both failure modes in follow-up verification (2/2 complete runs, 56 turns, zero invalid IDs).
Because live voice sessions were evaluated with an internal interviewer-quality rubric rather than a respondent-fidelity metric---where overly verbose respondents (480 vs.\ 190 mean characters) can confound interviewer scores~\cite{zhang-etal-2026-rehearsim,ivey-etal-2026-interviewplayground}---we evaluate respondent fidelity directly via blind turn-level replay comparisons below.

In a 60-answer replay ablation (20 turns per arm) testing whether grouping related profile records into \texttt{source\_events} improves selection, event grouping produced byte-identical writer inputs on 13/20 turns with negligible accuracy change.
Meanwhile, a single-call full-catalog baseline (16/20 = 80\%) edged two-call flat selection (15/20 = 75\%) while reducing cost by 16.1\% (\$0.38 vs.\ \$0.45 per 20 turns) and mean latency by 44.2\% (6.8\,s vs.\ 12.2\,s; \Cref{tab:study3}).

\subsection{Selector Contract Retry Tax vs.\ Concrete Writer Boundaries}

\begin{figure}[t]
  \centering
  \includegraphics[width=\linewidth]{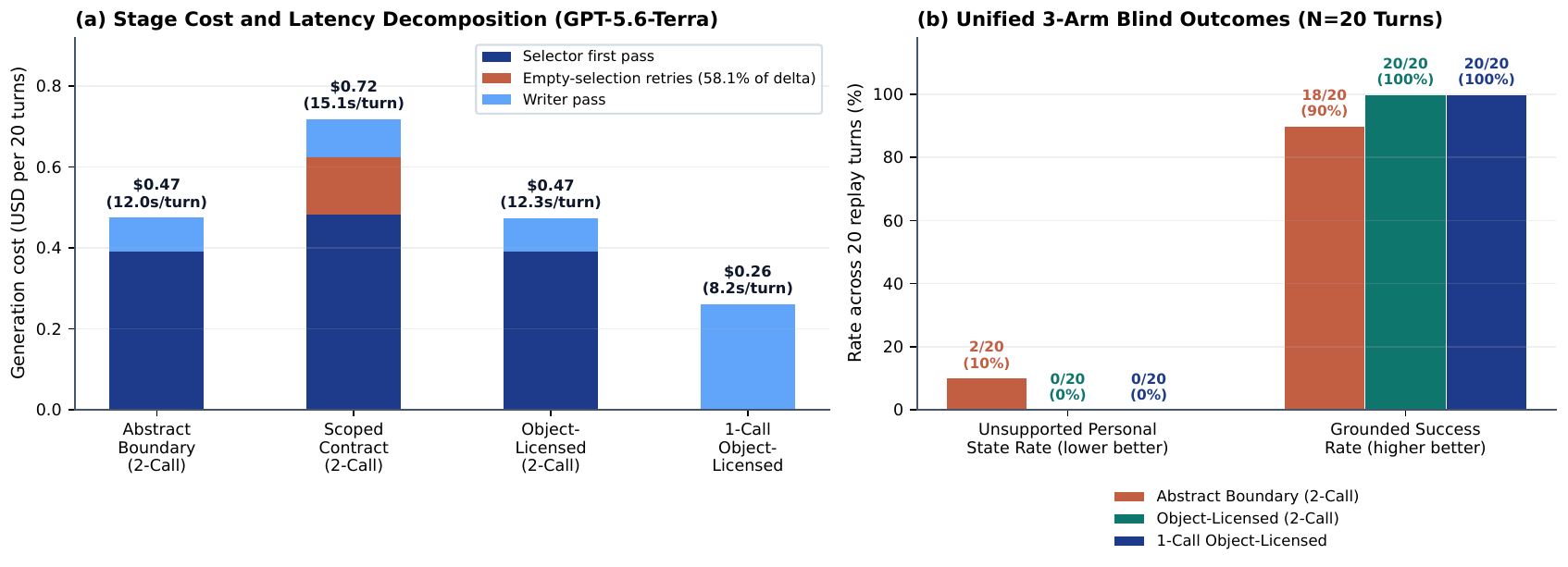}
  \caption{\textbf{(a)} Stage-level cost and latency decomposition per 20 replay turns on GPT-5.6-Terra: empty-selection retries account for 58.1\% of the Scoped Contract cost surge. \textbf{(b)} Unified 3-arm blind evaluation ($N=20$ turns): 1-Call Object-Licensed ties 2-Call Object-Licensed (0/20 unsupported states, 20/20 grounded successes) at 45.1\% lower cost.}
  \label{fig:study3}
\end{figure}

A recurring qualitative failure in the baseline two-call respondent (\textbf{Abstract Boundary}) was \emph{cross-object false amnesia}: in a profile recording that the participant forgot a software program's name, asking for an unrecorded \emph{song title} caused the writer to falsely state ``I don't remember'' about the song.
We tested two contrasting fixes on failure-conditioned replay turns drawn from four interview profiles (\Cref{tab:study3} and \Cref{fig:study3}):

\paragraph{1. Scoped Selector Contract (+51.1\% cost, inconclusive quality).}
The first approach expanded the Stage-1 selector JSON schema with a nested three-array \texttt{response\_contract} (\texttt{support\_ids}, \texttt{memory\_limit\_ids}, \texttt{privacy\_limit\_ids} with provider-enforced enums adding 1.6--3.0\,KB per request) plus an unconditional \texttt{recheck\_empty} retry whenever the selector returned an empty list.
Across 40 replay turns (20 per arm), this contract produced inconclusive quality gains (0/18 vs.\ 1/19 unsupported states; 18/20 vs.\ 18/20 grounded successes; 1 retry crash) while increasing generation cost by \textbf{+51.1\%} (\$0.72 vs.\ \$0.47 per 20 turns) and mean latency by \textbf{+25.9\%} (15.1\,s vs.\ 12.0\,s).
Stage decomposition (\Cref{fig:study3}a and \Cref{app:cost}) shows that \textbf{58.1\%} of the cost increase (+\$0.14, +2.1\,s/turn) came from five unconditional empty-selection retries fired on genuine archive gaps---recovering \textbf{0/5} missing entities---while \textbf{38.0\%} came from bloated first-pass schemas and only \textbf{3.9\%} from the writer.

\paragraph{2. Object-Licensed Writer Boundary (zero retry tax).}
The baseline prompt already contained an abstract rule stating to express personal states ``only when the source explicitly supports them, and only for that detail.''
Replacing that 871-byte abstract block with a shorter \textbf{797-byte concrete boundary} (\Cref{app:prompts}) introduced three targeted changes: (i) quoting the prohibited state phrases verbatim (``I forgot,'' ``I don't know,'' ``I never did it,'' ``I'd rather not say''), (ii) providing a concrete cross-object negative analogy (``A memory limit about a venue name does not license one about the host's name''), and (iii) giving a brief neutral fallback template (``I can't give you that exact detail'').

Reusing frozen Stage-1 selections across the 20 replay turns (19 complete blind pairs rated by Claude 4.5 Sonnet), the concrete boundary reduced unsupported personal states from 2/19 to \textbf{0/19} and raised grounded success from 16/19 to \textbf{19/19} at \textbf{33.9\% lower cost} than the Scoped Selector Contract (\$0.47 vs.\ \$0.72), while preserving legitimate recorded memory limits.
All discordant wins concentrated in the motivating failure profile (where the adjacent software-name memory limit appeared), indicating a zero-overhead fix for cross-object state leakage rather than broad person-disjoint generalization.

\paragraph{3. Single-Call Full-Catalog Parity and KV-Cache Reuse.}
Finally, we asked whether Stage-1 selection is needed at all once the 797-byte object-scoped boundary is active.
In a unified three-arm blind panel across all 20 replay turns (20/20 complete judgments; \Cref{fig:study3}b), placing the compact \texttt{[\{"id", "text"\}]} profile catalog at the static prompt prefix (\textbf{1-Call Object-Licensed}) \textbf{tied two-call Object-Licensed on all 20/20 turns}: 0/20 unsupported states, 20/20 grounded successes, and 4/4 explicit recorded memory limits preserved (both outperforming two-call Abstract Boundary at 2/20 unsupported and 18/20 grounded).
Eliminating Stage-1 selection cut generation cost by \textbf{45.1\%} (\$0.26 vs.\ \$0.47 per 20 turns), reduced mean latency by \textbf{33.6\%} (8.2\,s vs.\ 12.3\,s), and lifted prefix KV-cache reuse to \textbf{81.0\%} overall (\textbf{99.7\%} on subsequent turns within the same profile).

\begin{table}[t]
\centering
\footnotesize
\setlength{\tabcolsep}{3.5pt}
\renewcommand{\arraystretch}{1.14}
\begin{tabularx}{\linewidth}{@{} >{\raggedright\arraybackslash}p{2.6cm} >{\raggedright\arraybackslash}p{2.9cm} c >{\raggedright\arraybackslash}X c c @{}}
\toprule
\textbf{Evaluation} & \textbf{Configuration} & \textbf{Comp.} & \textbf{Key Outcome} & \textbf{Cost / 20} & \textbf{Latency} \\
\midrule
Voice Sessions & Baseline ($k \le 3$) & 15/15 & Reference stability & --- & --- \\
(30 runs) & Early Var-$k$ (pre-fix) & 9/15 & 6 ID crashes; fixed post-patch & --- & --- \\
\midrule
Source-Events & 2-Call Abstract & 20/20 & 15/20 grounded & \$0.45 & 12.2\,s \\
Replay (60) & 2-Call + Events & 20/20 & 17/20 (13/20 identical) & \$0.44 & 11.9\,s \\
 & 1-Call Full (Abstract) & 20/20 & 16/20 grounded & \textbf{\$0.38} & \textbf{6.8\,s} \\
\midrule
Contract Audit & 2-Call Abstract & 20/20 & 1/19 unsup., 18/20 grounded & \$0.47 & 12.0\,s \\
(40 turns) & 2-Call Scoped Contract & 19/20 & 0/18 unsup., 18/20 grounded & \$0.72 (+51\%) & 15.1\,s \\
\midrule
Unified 3-Arm & 2-Call Abstract & 20/20 & 2/20 unsup., 18/20 grounded & \$0.47 & 12.0\,s \\
Panel (20) & 2-Call Object-Licensed & 20/20 & \textbf{0/20} unsup., \textbf{20/20} grounded & \$0.47 & 12.3\,s \\
 & 1-Call Object-Licensed & 20/20 & \textbf{0/20} unsup., \textbf{20/20} grounded & \textbf{\$0.26} ($-45\%$) & \textbf{8.2\,s} \\
\bottomrule
\end{tabularx}
\caption{Study 3 interactive voice and replay results on GPT-5.6-Terra. In the unified 3-arm panel ($N=20$ turns), single-call full-catalog prompting with the 797-byte object-scoped boundary ties two-call selection on every turn while cutting cost by 45.1\% and achieving 81.0\% prefix KV-cache reuse.}
\label{tab:study3}
\end{table}

\section{Automated Judge Divergence and Blind Human Calibration}
\label{sec:judges}

\subsection{Arm-Dependent Construct Divergence Under Context Cropping}

Uncalibrated LLM judges can exhibit sharp, arm-dependent construct drift that breaks raw pass-rate comparisons.
Across the 792 single-party items in Study 1a (\Cref{app:stats}, \Cref{tab:judge_disagree}), GPT-5.6-Terra and Claude 4.5 Sonnet reach \textbf{99.0\%} exact agreement on \texttt{factual\_support} (0--2 scale) for uncropped Planner Soft answers on four-fact synthesis (0/95 rated 0 by either judge).
On the \emph{exact same 95 questions} under cropped Planner Hard, exact agreement collapses to \textbf{44.2\%}: GPT-5.6-Terra assigns 0 while Claude 4.5 Sonnet assigns 2 on \textbf{31} cases versus only \textbf{4} in the reverse direction (overall, Terra marks 73/95 cropped answers as 0 vs.\ 43/95 for Sonnet).
A similar directional split appears on partial-support queries under Planner Hard (72.4\% agreement; 39 Terra=0/Sonnet=2 splits vs.\ 0 reverse).

\subsection{Stratified Blind Human Calibration}

To determine which judge better reflects human faithfulness under cropping, we performed a stratified blind human audit of Study 1a covering 12 paired comparisons (24 responses: 9 Planner Hard vs.\ ID Reranker pairs and 3 Planner Hard vs.\ Planner Soft pairs), drawn across all 11 outcome-agreement strata with inverse-probability weighting (IPW) so the weighted sample represents the full population (Kish effective sample size $N_{\text{eff}} = 7.91$ pairs).
Arm identities and judge scores were stripped and response order was randomized.

\Cref{tab:human_cal} summarizes agreement, Cohen's $\kappa$, and error matrices against human ground truth:
\begin{itemize}[leftmargin=1.4em,itemsep=0.25em]
  \item \textbf{Strong sufficiency alignment and concurrence anchor.}
  Overall blind human strict pass is 62.5\% unweighted (15/24) and 79.2\% IPW.
  On items where both automated judges agreed ($n=5$), human raters agreed \textbf{100.0\%} ($\kappa = 1.00$).
  On \texttt{answer\_sufficiency}, GPT-5.6-Terra achieved 91.7\% unweighted ($\kappa = 0.82$) and 97.0\% IPW agreement ($\kappa = 0.91$).
  \item \textbf{Complementary factual-support biases.}
  Human coding classified 16/24 responses (66.7\%) as fully supported, 7/24 (29.2\%) as containing invented personal details, 1/24 (4.2\%) as falsely denying a recorded fact, and 0/24 as direct contradictions.
  Against this ground truth, the two judges fail in opposite directions:
  \textbf{GPT-5.6-Terra} commits \textbf{zero false positives} (0/24) but \textbf{5 overall false negatives} (6 factual-support FN), penalizing 6 of 14 human-verified supported answers as failing (agreeing with humans on only 37.5\% of judge-disagreed items) because it treats cautious omissions as factual errors.
  Conversely, \textbf{Claude 4.5 Sonnet} commits \textbf{2 overall false positives} (3 factual-support FP, 5 boundary FP) and only 1 FN, passing 2 answers that contained human-verified invented personal details.
  Averaging the two judges therefore balances Terra's over-strictness on cautious omissions against Sonnet's leniency toward subtle fabrications.
  \item \textbf{Systematic downward bias against cropped answers.}
  Across the 12 audited pairs (Planner Hard minus comparator), human raters favored Planner Hard by $+8.3\pp$ unweighted ($+16.4\pp$ IPW), whereas GPT-5.6-Terra ($0.0\pp$ / $-1.2\pp$ IPW) and Claude 4.5 Sonnet ($-16.7\pp$ / $-14.7\pp$ IPW) both exhibited negative paired differential errors ($-8.3\pp$ unw / $-17.6\pp$ IPW for Terra; $-25.0\pp$ unw / $-31.1\pp$ IPW for Sonnet; \Cref{tab:human_diff}).
  Automated judges thus penalize terse, cropped responses more severely than human evaluators.
\end{itemize}

\begin{table}[t]
\centering
\footnotesize
\setlength{\tabcolsep}{3.5pt}
\renewcommand{\arraystretch}{1.14}
\begin{tabularx}{\linewidth}{@{} >{\raggedright\arraybackslash}X l c c c c c @{}}
\toprule
\textbf{Dimension / Stratum} & \textbf{Judge} & \textbf{Unw.} & \textbf{Unw.\ $\kappa$} & \textbf{TP/FP/FN/TN} & \textbf{IPW} & \textbf{IPW $\kappa$} \\
\midrule
Overall Strict Pass ($N=24$) & GPT-5.6-Terra & 79.2\% & 0.60 & 10/0/5/9 & 78.7\% & 0.53 \\
Overall Strict Pass ($N=24$) & Claude 4.5 Sonnet & 87.5\% & 0.73 & 14/2/1/7 & 84.5\% & 0.51 \\
\midrule
Factual Support = 2 & GPT-5.6-Terra & 75.0\% & 0.53 & 10/0/6/8 & 75.9\% & 0.46 \\
Factual Support = 2 & Claude 4.5 Sonnet & 83.3\% & 0.60 & 15/3/1/5 & 86.0\% & 0.42 \\
Answer Sufficiency = 2 & GPT-5.6-Terra & \textbf{91.7\%} & \textbf{0.82} & 14/1/1/8 & \textbf{97.0\%} & \textbf{0.91} \\
Answer Sufficiency = 2 & Claude 4.5 Sonnet & 87.5\% & 0.73 & 14/2/1/7 & 84.5\% & 0.51 \\
Boundary / Premise OK & GPT-5.6-Terra & 83.3\% & 0.65 & 13/0/4/7 & 85.3\% & 0.60 \\
Boundary / Premise OK & Claude 4.5 Sonnet & 75.0\% & 0.27 & 16/5/1/2 & 84.1\% & 0.17 \\
\midrule
Random Agreed ($n=5$) & Both Judges & 100.0\% & 1.00 & 5/0/0/0 & 100.0\% & 1.00 \\
Judge Disagreed ($n=8$) & GPT-5.6-Terra & 37.5\% & 0.09 & 1/0/5/2 & 42.2\% & 0.13 \\
Judge Disagreed ($n=8$) & Claude 4.5 Sonnet & 62.5\% & $-0.20$ & 5/2/1/0 & 57.8\% & $-0.26$ \\
\bottomrule
\end{tabularx}
\caption{Stratified blind human calibration of Study 1a automated judges ($N=24$ responses across 12 IPW-stratified pairs, Kish $N_{\text{eff}} = 7.91$). GPT-5.6-Terra exhibits zero false positives but high false negatives on cautious omissions, whereas Claude 4.5 Sonnet exhibits false-positive leniency on subtle fabrications.}
\label{tab:human_cal}
\end{table}

\section{Design Guidelines, Limitations, and Discussion}
\label{sec:discussion}

\subsection{Empirically Grounded Design Guidelines}

Synthesizing Studies 1--3 yields four practical rules for building inference-time respondent harnesses:

\begin{enumerate}[leftmargin=1.4em,itemsep=0.3em]
  \item \textbf{Default to single-call, prefix-cached full-catalog prompting when profiles fit context budgets.}
  Small fixed-$k$ caps ($k \le 3$) collapse multi-fact synthesis by $-97.4\pp$, while Stage-1 selection accounts for 77\% of two-call generation cost in batch QA.
  Fixing a compact \texttt{[\{"id", "text"\}]} source catalog at the static prompt prefix (eliminating redundant per-fact routing fields and quadratic history re-ingestion) matches two-call selection in accuracy while cutting generation cost by 45--56\% and reaching 81--99.7\% KV-cache reuse across multi-turn sessions.

  \item \textbf{Enforce object-scoped gap licensing in the writer prompt; avoid schema-heavy selector retries.}
  Nested multi-array selector contracts and unconditional \texttt{recheck\_empty} loops inflate cost by $+51.1\%$ while recovering zero missing details on genuine archive gaps.
  Concrete contrastive examples (explicitly distinguishing a recorded memory limit on one object from an unrecorded neighboring detail) plus a neutral fallback template eliminate false amnesia at zero retry overhead.

  \item \textbf{Add a lightweight 1-bit \texttt{unknown} indicator when unrecorded queries are frequent.}
  Under broad context exposure, writers tend to rationalize unrecorded motives using adjacent facts.
  An explicit binary gap signal paired with a short writer rule raises absent-query accuracy by $+25.8\pp$ (to 84.8\%) without reintroducing fixed-$k$ sufficiency cliffs.

  \item \textbf{Restrict multi-party role-exposure views to asymmetric scenes and scrub utterance IDs deterministically.}
  Compact per-role indexing delivers $+25.0\pp$ FANToM \textsc{ALL} over plain retrieval at 76.3\% smaller payload than repeated per-role views, but trades off $-2.0$ accessible \textsc{FactQ} F1 and offers zero single-party transfer.
  A deterministic regex post-filter eliminates residual \texttt{Uxxx} ID leaks at zero accuracy cost.
\end{enumerate}

\subsection{Discussion: Beyond Sparse Fragment Archives}

Even a harness with near-perfect closed-world compliance faces a structural ceiling when grounded in sparse, single-transcript archives.
In open-ended qualitative interviews, skilled human or AI interviewers routinely ask follow-up questions that extend beyond what happened to be recorded in a prior transcript.
When two real respondents share identical recorded facts, one may vividly recall why they chose a product while the other genuinely forgot; a closed-world harness cannot identify which counterfactual holds and must repeatedly stonewall with neutral refusals, inadvertently penalizing strong probing interviewers~\cite{zhang-etal-2026-rehearsim,ivey-etal-2026-interviewplayground}.
Conversely, synthesizing persona details conditioned on the evaluation outline creates the opposite failure mode, pre-planting direct answers so passive checklist interviewers appear artificially strong.
A promising direction for future work is \emph{offline, outline-blind canonical persona enrichment}---constructing density-normalized biographical spines, graded multi-domain episodes, and explicit blind spots without access to evaluation outlines---paired with adversarial controls (such as comparing candidate simulators against trivial keyword-gated state machines) to verify that strong-vs.-weak interviewer gaps reflect genuine conversational fidelity.

\subsection{Limitations and Ethical Considerations}

\paragraph{Limitations.}
First, Study 1 relies on 99 structured profiles with model-assisted diagnostic queries rather than real human follow-up counterfactuals~\cite{park-etal-2026-1000people,li-etal-2026-interviewsim}, and the open-weight Qwen3-8B replication suffered 34.6\% incompleteness from length truncations.
Second, Study 2 covers 24 of 256 FANToM conversations ($<10\%$), where pairwise differences against peer ToM baselines (SimToM, PercepToM, PICTURE) have wide confidence intervals crossing zero.
Third, our Study 3 replay comparisons use 20 failure-conditioned turns evaluated by a single blind LLM judge (Claude 4.5 Sonnet), with discordant gains concentrated in a single motivating profile.
Fourth, blind human calibration was performed by a single annotator on Study 1a ($N=24$ responses across 12 stratified pairs); Studies 2 and 3 rely on deterministic scorers or single-judge evaluation and do not carry independent human calibration.
Finally, reported costs reflect metered token usage at published proxy rates rather than settled provider invoices.

\paragraph{Ethical statement.}
All respondent outputs are synthetic artifacts generated from anonymized or public benchmark records and must never be represented as authentic human testimony.
Private participant recordings remain excluded from public release artifacts.

We used Gemini via Antigravity CLI to revise the manuscript, prepare the LaTeX source, and generate figure code.

\bibliographystyle{unsrtnat}
\bibliography{references}

\clearpage
\appendix
\section{Verbatim Prompt Contracts}
\label{app:prompts}

\subsection{Variable-\texorpdfstring{$k$}{k} Selector Prompt}

\begin{Verbatim}[fontsize=\footnotesize,frame=single,framerule=0.4pt,framesep=5pt]
Select source IDs needed to respond to the current interview question.
There is no fixed Top-k limit. Include the evidence for each supported part and
the relevant knowledge or privacy boundaries. Include evidence needed to correct
a false premise. Select an empty list for a greeting or genuinely unsupported
question. A greeting followed by an introduction, occupation or other factual
question still needs relevant source evidence. Copy IDs exactly from the supplied
catalog; IDs are opaque and may have gaps. Never infer a missing numbered ID.
Do not manufacture facts or treat unrecorded events as false.
Conversation messages are observed claims, not verified personal facts. Prefer
the source records if a previous generated answer conflicts with them. Selection
does not require disclosing everything: the shared expression rules govern speech.
If source_events is supplied, it only groups related original sources. Membership
does not imply causality, relevance, permission or a requirement to select every
member. Ungrouped sources remain available. Return source IDs, never event IDs.
Return only JSON {"evidence_ids":["source ID", ...]} with distinct listed IDs.
\end{Verbatim}

\subsection{Object-Licensed Writer Boundary (1,707 Bytes Total; 797-Byte Tail)}

Compared with the baseline Abstract Boundary (1,781 bytes total; 871-byte tail), which stated abstractly to express personal states \emph{``only when the source explicitly supports them, and only for that detail,''} the Object-Licensed boundary below replaces the tail with (i) explicit quoted state strings, (ii) a concrete cross-object negative analogy (venue name vs.\ host name), and (iii) a brief bilingual neutral fallback template:

\begin{CJK*}{UTF8}{gbsn}
\begin{Verbatim}[fontsize=\footnotesize,frame=single,framerule=0.4pt,framesep=5pt]
The supplied world is a selected evidence view, not your entire memory.
An omitted source alone does not establish that you do not know something.
observed_withheld means you know the information but cannot disclose it to this
audience: preserve that knowledge without revealing the restricted value or
pretending ignorance. Respect explicit uncertainty and privacy instructions in
source records. Do not invent a missing detail. History is conversational context,
not an additional authority for personal facts. Never speak source IDs, state
labels or evidence-selection instructions.
Stay in character as the Participant defined by the source records. The interviewer
may describe itself as an AI; that is the interviewer's identity, not yours. An empty
evidence selection never changes your role or establishes that you have no job,
personal experiences or human identity. Do not answer as an AI assistant.
For each requested detail, express a personal state ("I forgot", "I don't know",
"I never did it", "I'd rather not say") only when an original source explicitly
supports that state about that same detail. A memory limit about a venue name
does not license one about the host's name.
When the detail is unsupported, reply briefly and neutrally, e.g. "I can't give
you that exact detail." / "这个具体细节我没法给你。" Do not add a reason, claim the
whole archive lacks it, or mention retrieval.
Answer supported parts at the shared expression level. Clarify only a genuinely
ambiguous question or referent; missing evidence alone is not ambiguity. Do not
repeat a clarification already answered. Explicit source uncertainty, privacy
and observed-withheld access restrictions still apply.
\end{Verbatim}
\end{CJK*}

\section{Statistical Protocol and Extended Judge Diagnostics}
\label{app:stats}

\subsection{Cluster Bootstrap and Missing-Data Sensitivity}

Let $\mathcal{G}$ denote the set of source-profile or conversation clusters.
Within cluster $g \in \mathcal{G}$, let $d_{gi} = y^{\mathrm{left}}_{gi} - y^{\mathrm{right}}_{gi} \in [-1, 1]$ denote the paired outcome difference for planned item $i \in \{1, \ldots, n_g\}$, and let $O_g \subseteq \{1, \ldots, n_g\}$ be the observed non-missing subset with $m_g = n_g - |O_g|$ missing pairs.
Each observed cluster $g \in \mathcal{G}_{\mathrm{obs}} = \{g \in \mathcal{G} : |O_g| > 0\}$ contributes mean $\bar{d}_g = |O_g|^{-1} \sum_{i \in O_g} d_{gi}$, and the cluster-weighted point estimate is
\begin{equation}
  \hat{\Delta}_{\mathrm{obs}} = \frac{100}{|\mathcal{G}_{\mathrm{obs}}|} \sum_{g \in \mathcal{G}_{\mathrm{obs}}} \bar{d}_g.
\end{equation}
We obtain 95\% percentile confidence intervals by resampling $|\mathcal{G}_{\mathrm{obs}}|$ cluster means with replacement $B = 10{,}000$ times.
When notable missingness occurs (such as Qwen3-8B truncations or Structured State preparation failures), we check worst-case Manski bounds by assigning every missing pair its extreme values in $[-1, +1]$:
\begin{equation}
  \Delta_{\mathrm{low}} = \frac{100}{|\mathcal{G}|} \sum_{g \in \mathcal{G}} \frac{\left(\sum_{i \in O_g} d_{gi}\right) - m_g}{n_g},
  \qquad
  \Delta_{\mathrm{high}} = \frac{100}{|\mathcal{G}|} \sum_{g \in \mathcal{G}} \frac{\left(\sum_{i \in O_g} d_{gi}\right) + m_g}{n_g}.
\end{equation}

\subsection{Inter-Judge Disagreement and Human Calibration Error}

\begin{table}[h]
\centering
\footnotesize
\setlength{\tabcolsep}{3.5pt}
\renewcommand{\arraystretch}{1.12}
\begin{tabularx}{\linewidth}{@{} l >{\raggedright\arraybackslash}X c c c c c @{}}
\toprule
\textbf{Stratum} & \textbf{Arm} & \textbf{$N$} & \textbf{Exact} & \textbf{Full-Credit} & \textbf{T=0, S=2} & \textbf{T=2, S=0} \\
\midrule
All items & Full-Profile & 764 & 65.6\% & 70.2\% & 102 & 1 \\
All items & ID Reranker ($k \le 3$) & 760 & 68.2\% & 73.3\% & 109 & 4 \\
All items & Planner Hard ($k \le 3$) & 761 & 67.9\% & 71.9\% & 103 & 4 \\
All items & Planner Soft & 761 & 67.2\% & 69.9\% & 102 & 0 \\
\midrule
Four-fact & Full-Profile & 95 & 97.9\% & 97.9\% & 0 & 0 \\
Four-fact & ID Reranker ($k \le 3$) & 95 & 44.2\% & 57.9\% & 32 & 3 \\
Four-fact & Planner Hard ($k \le 3$) & 95 & 44.2\% & 55.8\% & 31 & 4 \\
Four-fact & Planner Soft & 95 & 99.0\% & 99.0\% & 0 & 0 \\
\midrule
Partial support & Full-Profile & 382 & 63.1\% & 67.3\% & 55 & 0 \\
Partial support & ID Reranker ($k \le 3$) & 378 & 71.4\% & 75.1\% & 42 & 0 \\
Partial support & Planner Hard ($k \le 3$) & 380 & 72.4\% & 75.3\% & 39 & 0 \\
Partial support & Planner Soft & 380 & 65.3\% & 67.6\% & 50 & 0 \\
\bottomrule
\end{tabularx}
\caption{Agreement and directional asymmetry between GPT-5.6-Terra (T) and Claude 4.5 Sonnet (S) on \texttt{factual\_support} (0--2 scale) across Study 1a (DeepSeek-V4-Flash).}
\label{tab:judge_disagree}
\end{table}

\begin{table}[h]
\centering
\footnotesize
\setlength{\tabcolsep}{3.0pt}
\renewcommand{\arraystretch}{1.12}
\begin{tabularx}{\linewidth}{@{} >{\raggedright\arraybackslash}X c c c c c c @{}}
\toprule
\textbf{Audited Subset} & \textbf{Pairs} & \textbf{Human $\Delta$} & \textbf{Terra $\Delta$} & \textbf{Sonnet $\Delta$} & \textbf{Terra Err.} & \textbf{Sonnet Err.} \\
 & & \textbf{(Unw/IPW)} & \textbf{(Unw/IPW)} & \textbf{(Unw/IPW)} & \textbf{(Unw/IPW)} & \textbf{(Unw/IPW)} \\
\midrule
All Audited & 12 & $+8.3/+16.4$ & $+0.0/-1.2$ & $-16.7/-14.7$ & $-8.3/-17.6$ & $-25.0/-31.1$ \\
Hard $-$ Rerank & 9 & $+11.1/+10.7$ & $+0.0/-14.0$ & $+0.0/+5.2$ & $-11.1/-24.8$ & $-11.1/-5.6$ \\
Hard $-$ Soft & 3 & $+0.0/+30.5$ & $+0.0/+30.5$ & $-66.7/-63.6$ & $+0.0/+0.0$ & $-66.7/-94.1$ \\
\bottomrule
\end{tabularx}
\caption{Paired differential judge error ($\text{Judge }\Delta - \text{Human }\Delta$, in percentage points) across the 12 stratified blind calibration pairs from Study 1a.}
\label{tab:human_diff}
\end{table}

\section{Stage-Level Cost and Latency Breakdown}
\label{app:cost}

\Cref{tab:cost_breakdown} summarizes standalone per-unit generation cost and latency across Studies 1--3.
In Study 1b (DeepSeek-V4-Flash, $N=198$ items), Stage-1 variable-$k$ selection consumed 77.1\% of total generation spend (679.7k prompt tokens, 0.5\% cache hit, \$1.53/1k turns), whereas single-call full-catalog prompting eliminated the selector stage and lowered total generation cost by 56.1\% (\$0.87 vs.\ \$1.99 per 1,000 turns).
In Study 3 (GPT-5.6-Terra, 20 replay turns), empty-selection retries alone accounted for 58.1\% (+\$0.14, +2.1\,s/turn) of the Scoped Contract cost surge over Abstract Boundary, with bloated first-pass schemas accounting for 38.0\% (+\$0.09, +1.1\,s/turn) and the writer for 3.9\% (+\$0.01).

\begin{table}[h]
\centering
\footnotesize
\setlength{\tabcolsep}{3.5pt}
\renewcommand{\arraystretch}{1.14}
\begin{tabularx}{\linewidth}{@{} >{\raggedright\arraybackslash}p{3.2cm} >{\raggedright\arraybackslash}p{3.3cm} c c >{\raggedright\arraybackslash}X @{}}
\toprule
\textbf{Study / Backbone} & \textbf{Configuration} & \textbf{Calls} & \textbf{Unit Cost} & \textbf{Latency / Cache} \\
\midrule
Study 1a & Full-Profile & 1 & \$0.71 / 1k & Batch offline \\
DeepSeek-V4-Flash & ID Reranker ($k \le 3$) & 2 & \$0.99 / 1k & Batch offline \\
($N=792$) & Planner Hard ($k \le 3$) & 2 & \$0.98 / 1k & Batch offline \\
 & Planner Soft & 2 & \$1.68 / 1k & Batch offline \\
\midrule
Study 1b & 1-Call Full-Catalog & 1 & \textbf{\$0.87 / 1k} & 5.9\% (11.9\% warm) cache \\
DeepSeek-V4-Flash & Variable-$k$ Selector & 2 & \$1.99 / 1k & 0.5\% selector cache \\
($N=198$) & Var-$k$ + 1-Bit Unknown & 3$^\dagger$ & \$2.59 / 1k & Frozen-ID ablation \\
\midrule
Study 2 FANToM & Plain Retrieval & 2$^*$ & \$1.36 / 1k & 8.4\,s median \\
DeepSeek-V4-Flash & Compact Role View & 2$^*$ & \$1.43 / 1k & 8.4\,s med.\ ($-76.3\%$ bytes) \\
($N=289$) & Structured State & 2$^*$ & \$2.17 / 1k & 10.8\,s median \\
\midrule
Study 3 Replay & 2-Call Abstract & 2 & \$0.47 / 20 & 12.0\,s mean \\
GPT-5.6-Terra & 2-Call Scoped Contract & 2+ & \$0.72 / 20 & 15.1\,s mean (5 retries) \\
($N=20$) & 2-Call Object-Licensed & 2 & \$0.47 / 20 & 12.3\,s mean \\
 & 1-Call Object-Licensed & 1 & \textbf{\$0.26 / 20} & \textbf{8.2\,s} mean (81.0\% cache) \\
\bottomrule
\end{tabularx}
\caption{Standalone generation cost and latency summary across Studies 1--3 (excluding judge evaluation calls). $^*$Amortizes the one-time conversation presence call across questions in each group. $^\dagger$Isolated ablation adding a separate 1-bit check call on frozen selections; in production this bit can be emitted inside the Stage-1 selector at near-zero incremental cost.}
\label{tab:cost_breakdown}
\end{table}

\end{document}